\documentclass{article}

\usepackage[preprint]{neurips_2024}
\usepackage[pdftex]{graphicx}
\usepackage[dvipsnames]{xcolor}
\usepackage[utf8]{inputenc} 
\usepackage[T1]{fontenc}    
\usepackage{hyperref}       
\usepackage{url}            
\usepackage{booktabs}       
\usepackage{amsfonts}       
\usepackage{nicefrac}       
\usepackage{microtype}      
\usepackage{xcolor}         
\usepackage{float}
\usepackage[raster,most]{tcolorbox}
\setcitestyle{numbers,square}
\usepackage{enumitem}
\usepackage{multirow}
\usepackage{multicol}
\usepackage{tikz}
\usepackage[most]{tcolorbox}
\usetikzlibrary{arrows.meta, positioning}
\usepackage{hyperref}
\usepackage{makecell}

\usepackage{ctex}

\title{Xing-Audio4.0-ASR Technical Report}

\definecolor{gray}{HTML}{777777}
\definecolor{}{HTML}{00008B}

\author{
    Xing-Audio Team
    \\
    Xingchen AGI Lab, China Telecom
}

\begin{document}
\maketitle
\renewcommand{\thefootnote}{}
\setcounter{footnote}{0}

\begin{abstract}

Traditional Automatic Speech Recognition (ASR) treats speech-to-text conversion as literal verbatim transcription, falling short of real-world demands for text normalization, disfluency removal, dialectal translation, contextual adaptation, and speech-grounded structuring. To bridge this gap, we advance \textbf{Generative Speech Recognition (GSR)}, an instruction-following, audio-grounded paradigm structured into a four-level progressive hierarchy: \textit{Verbatim Transcription}, \textit{Normalized Reformulation}, \textit{Semantic Reformulation}, and \textit{Speech-Grounded Structuring}. Building upon this paradigm, we present \textbf{Xing-Audio4.0-ASR}, a unified speech foundation model integrating a speech encoder, a Mixture-of-Experts (MoE) adapter, a CTC auxiliary branch, and a pretrained Large Language Model (LLM). To alleviate the latency bottleneck of autoregressive LLM decoding without compromising accuracy, we further develop \textbf{Domino}, a speculative decoding draft model that decouples causal dependency modeling from parallel block drafting via a low-rank logit-space correction head, achieving $3.67\times$--$7.98\times$ decoding speedup across diverse test sets. Xing-Audio4.0-ASR is trained on a large-scale multilingual and multi-dialectal corpus covering 13 major language/dialect categories and 60 regional varieties through a three-stage pipeline: (1)~\textbf{ReCoT} (\textit{Repeat, Continuation, and Think}) self-distillation for speech--text alignment, (2)~structured fine-tuning for Semantic Reformulation incorporating disfluency removal, dialect-to-Mandarin translation, and perturbed contextual synthesis, and (3)~reinforcement learning with \textbf{Reverse Hard-Case Mining} and a \textbf{Four-Dimensional Verifiable Reward}. To systematically evaluate these capabilities, we conduct extensive experiments using the \textbf{GSREval benchmark} alongside additional public benchmarks and internal telecommunications corpora, covering foundational ASR, multi-dialect recognition, dialectal translation, smart summarization, contextual awareness, speaker diarization, and turn state detection. Results against leading industry APIs demonstrate strong performance across both public and real-world scenarios---reaching 25.48\% overall WER on GigaSpeechBench, 11.95\% on WenetSpeech dialects, 4.61\%--5.90\% DER on public meeting diarization benchmarks, and up to 98.92\% turn-detection accuracy. Evaluation scripts and protocols for Xing-Audio4.0-ASR will be released to facilitate reproducible research.

\end{abstract}

\section{Introduction}

Automatic Speech Recognition (ASR) has achieved remarkable progress in recent years, driven by advances in deep learning, large-scale speech corpora, and foundation models. Traditional ASR systems~\cite{yao2024zipformer,graves2006connectionist,graves2014towards,zhang2022wenet} primarily treat speech recognition as a verbatim transcription task, converting spoken audio into literal text evaluated by surface-level edit-distance metrics such as Character Error Rate (CER) and Word Error Rate (WER). While effective for standard transcription, this rigid paradigm falls short of meeting the diverse demands of real-world human--computer interaction.

In practical communication scenarios, users often expect far more than word-for-word transcripts. Depending on the application context and user intent, spoken content frequently needs to be normalized, disfluency-cleaned, translated, summarized, or organized into structured representations. Spontaneous speech naturally contains hesitations, repetitions, incomplete utterances, and colloquialisms that degrade readability if transcribed literally~\cite{liao2025nvspeech,ye2025scalable,bian2026qwen}; regional dialects may require translation into standardized Mandarin; and multi-party meetings demand contextual entity resolution, speaker attribution, and conversational turn tracking. Addressing these needs requires moving beyond acoustic matching toward semantic understanding and instruction-guided generation.

With the rapid convergence of Large Language Models (LLMs) and Speech Language Models (SLMs)~\cite{radford2023robust,bian2026qwen,xu2026fireredasr2s,yin2026hy,chen2025goat,huang2025step,xie2026nim4,bai2024seed,zhang2026spark}, speech recognition is transitioning toward a more flexible, instruction-following paradigm known as \textbf{Generative Speech Recognition (GSR)}~\cite{wang2026transcription,chen2023hyporadise}. Unlike conventional ASR, GSR does not enforce a strict one-to-one lexical correspondence between audio and text. Instead, it generates fluent, task-appropriate outputs grounded in the input speech, supplemented by contextual cues and governed by user instructions. Within this paradigm, the audio provides the primary factual grounding, external context supplies supplementary references, and instructions dictate the form and granularity of transformation.

We conceptualize the evolution of GSR capabilities into a four-level progressive hierarchy: (1)~\textbf{Verbatim Transcription}, which faithfully preserves spoken content; (2)~\textbf{Normalized Reformulation}, which introduces text normalization and light linguistic refinement while retaining original semantics; (3)~\textbf{Semantic Reformulation}, which performs deeper comprehension, disfluency removal, dialectal translation, and content reorganization for high readability; and (4)~\textbf{Speech-Grounded Structuring}, which extracts and presents structured signals---such as speaker attribution and conversational turn states---directly grounded in acoustic and semantic cues. Together, these four levels establish a unified framework for designing and evaluating modern speech foundation models.

Guided by this hierarchy, we present \textbf{Xing-Audio4.0-ASR}, a unified GSR foundation model engineered for multilingual and multi-dialectal speech understanding~\cite{li2024chinese,xu2025leveraging,meng2026dolphin,zhang2026spark}, contextual awareness, and instruction-guided generation. Xing-Audio4.0-ASR adopts a hybrid architecture comprising a speech encoder and a pretrained LLM bridged by a lightweight Mixture-of-Experts (MoE) adapter~\cite{fedus2022review,mu2025mixture}, together with a Connectionist Temporal Classification (CTC) auxiliary branch~\cite{graves2006connectionist} to strengthen fine-grained acoustic representation learning. Furthermore, to overcome the high latency of autoregressive LLM-ASR decoding without sacrificing accuracy, we develop \textbf{Domino}~\cite{huang2026domino}, a lightweight speculative decoding draft model that decouples causal dependency modeling from parallel block drafting via a low-rank logit-space correction head, achieving up to $7.98\times$ decoding speedup while preserving exact output equivalence.

To achieve strong generalization across diverse linguistic and acoustic conditions, Xing-Audio4.0-ASR is trained on a large-scale multilingual and multi-dialectal corpus covering 13 major language and dialect categories and 60 fine-grained regional varieties, systematically standardized with inverse text normalization (ITN) and punctuation restoration. Alongside speech encoder optimization and dialect-oriented LLM adaptation, we adopt a three-stage progressive training pipeline:
(1)~\textbf{Stage~1} establishes cross-modal speech--text alignment and general speech intelligence via our \textbf{ReCoT} (\textit{Repeat, Continuation, and Think}) self-distillation framework~\cite{blsp,desta,desta2,deng2026speech};
(2)~\textbf{Stage~2} jointly fine-tunes the MoE adapter and LLM backbone for Semantic Reformulation through structured data curation covering disfluency removal, dialect-to-Mandarin translation, and perturbed contextual feature synthesis; and
(3)~\textbf{Stage~3} applies reinforcement learning (RL) with \textbf{Reverse Hard-Case Mining} and a \textbf{Four-Dimensional Verifiable Reward} (balancing transcription accuracy, post-processing accuracy, dual-hotword F1, and format compliance) to sharpen instruction adherence, entity recall, and audio-grounded faithfulness~\cite{elfwing2018silu,hou2025biaswords,guo2025deepseekr1}.

This technical report details the architectural design of Xing-Audio4.0-ASR (including the Domino speculative decoding module), the construction of its multi-stage training data, and its three-stage optimization methodology. To systematically assess both foundational recognition and advanced generative and structuring capabilities, we evaluate Xing-Audio4.0-ASR (via its production API) on the \textbf{GSREval benchmark}~\cite{wang2026transcription} together with additional public benchmarks and internal telecommunications corpora. Extensive experiments spanning general and telephone-channel ASR, multi-dialect ASR, dialectal speech translation, smart text summarization, contextual awareness and utilization, speaker diarization, and turn state detection demonstrate the accuracy, robustness, and inference efficiency of Xing-Audio4.0-ASR against leading industry APIs.

\section{The Concept of GSR}

Broadly defined, text-based LLMs operate as autoregressive conditional generative models that unify input and output spaces through tokens, modeling the joint probability distribution of text sequences via discriminative cross-entropy loss. Recent strides in LLM development have underscored their formidable generative capacity.

When applied to traditional speech recognition under an Encoder-Adapter-LLM framework, maximizing this generative power motivates the shift toward Generative Speech Recognition (GSR). As highlighted by Prof. Kaiming He in his MIT lecture, viewing traditional classification through a generative perspective expands it from a closed-vocabulary task into an open-vocabulary recognition problem. In other words, GSR outputs need not be strictly unique; rather, they should yield user-centric, task-appropriate text grounded in the underlying speech while adhering to context-specific prompts. Bear in mind, the key point is speech grounding: every generated output must remain supported by the input speech and any explicitly provided contextual information.

To address both supplementary features in conventional ASR (e.g., hotword adaptation, punctuation restoration) and real-world deployment demands (e.g., speech disfluency removal, dialect transcription), we stratify the GSR paradigm into four progressive tiers: literal transcription (ASR), canonical reformulation, semantic reformulation, and speech-grounded structuring.

In this technical report, the main field of the four tiers are described as follows:
\begin{itemize}
    \item Literal Transcription: it corresponds to
the conventional ASR setting for one-to-one transcription.
    \item Canonical Reformulation: it permits surface-form reformulations while preserving the complete semantic content of the utterance, which includes punctuation restoration, sentence segmentation, capitalization, and inverse text normalization (ITN). 
    \item Semantic Reformulation: it further extends the reformulation capability, which includes operations such as disfluency removal, paraphrasing, dialect normalization, and speech translation.
    \item Speech-Grounded Structuring: speech is transformed into structured semantic representations rather than transcript-like text, including information extraction, intent representation, meeting summarization, speaker-attributed transcripts, and structured JSON generation.
\end{itemize}

In this work, we mainly focused on the first three tiers. For more formal and technical descriptions of GSR, please refer to our GSR-Benchmark paper. 

\section{The Architecture of Xing-Audio-ASR-4.0}

\begin{figure}[!htbp]
	\centering
	\includegraphics[width=1\linewidth]{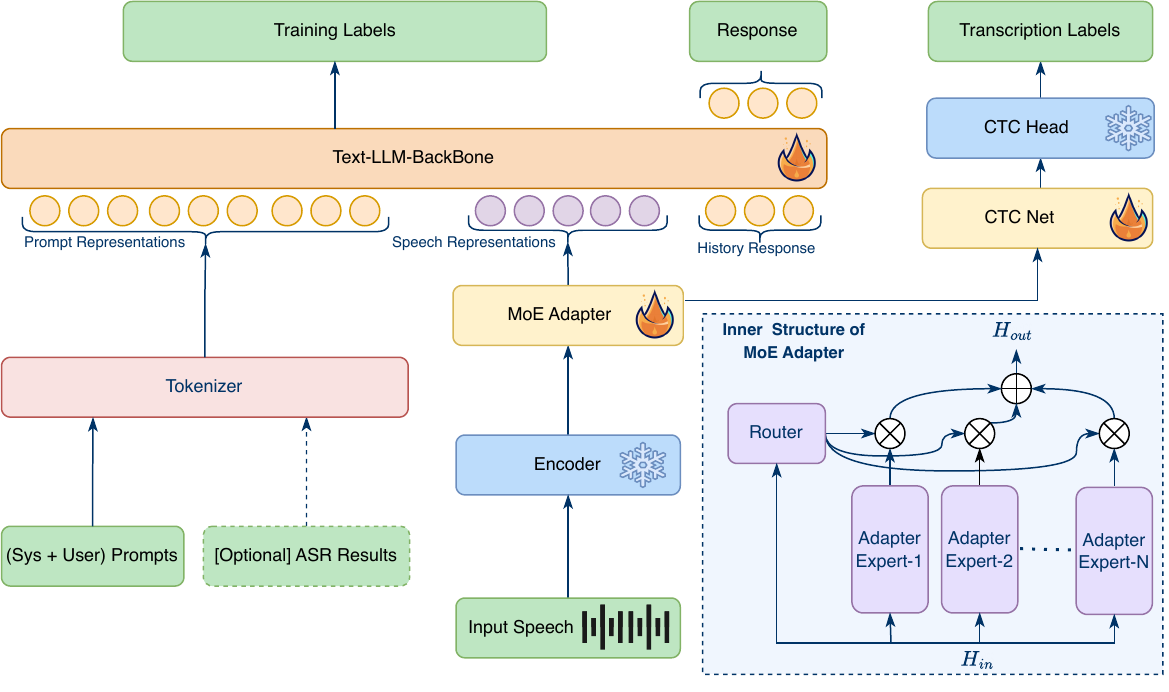} 
        \vspace{-1em}
	\caption{TeleAGI-GSR-2.0 Framework}
	\label{fig:framework}
\end{figure}

The architecture of Xing-Audio-ASR-4.0 is illustrated in Fig.~\ref{fig:framework}. The proposed system adopts and extends the Encoder-Adapter-LLM architecture. Specifically, it comprises an Encoder module, an Adapter module, an Auxiliary-Training module, and a pre-trained large language model (LLM). In the following sections, we will elaborate on the details of each module.

\subsection{Encoder Module}

Within this framework, we employ an attention-based encoder that takes 40-dimensional high-resolution Mel-frequency cepstral coefficients (MFCCs), sampled at 100 Hz, as input. The input features are first processed by a convolutional down-sampling module to yield dimensionality-reduced representations at 50 Hz, which are subsequently fed into a six-layer cascaded multi-head attention block architecture to generate 768-dimensional embeddings. To ensure the robustness of the encoder when subsequently handling diverse Chinese dialects, we attach a four-layer attention-based decoder, pre-trained using the attention-based encoder-decoder (AED) criterion~\cite{zhang2022wenet}. This decoder features an output vocabulary of 9,980 dimensions, encompassing 800 English byte-pair encoding (BPE) units~\cite{galle2019investigating}, as well as frequently used Mandarin and Chinese dialect characters. Furthermore, a dynamic chunk mechanism is integrated to support both streaming and non-streaming speech processing during training~\cite{yao2021wenet}. Since it is pre-trained under traditional ASR paradigms, the encoder extracts highly informative representations from raw speech inputs, effectively reducing entropy to achieve information purification.

\subsection{Adapter Module}
To address the differences in linguistic characteristics and data resource availability across dialects, we introduce a Mixture-of-Experts (MoE) architecture into the adapter to enhance the model’s ability to capture diverse dialectal features. Specifically, the router performs average pooling over the utterance-level speech features produced by the encoder, compressing the variable-length feature sequence into a single utterance representation. A shared lightweight network then computes the gating weights for each expert sub-network, and the final output is obtained as the weighted sum of all expert outputs:
\begin{equation}
    y = \sum_{k=1}^{K} g_k(\mathbf{X}) \, E_k(\mathbf{X}),
\end{equation}
where  $g (X)$  denotes the activation weight assigned by the router to the $k$-th expert, and each expert model $E_k$ adopts a multi-head attention (MHA) architecture. Consequently, features of different dialects can be dynamically routed to the most suitable experts, thereby improving the overall modeling capability.

\subsection{LLM Module}
Auxiliary-Training Module
Modality alignment between speech and text has always been crucial to the success of Speech Large Language Models (SLMs). While the Encoder-Adapter-LLM architecture enhances semantic alignment, we introduce a CTC-based auxiliary training module to further bolster precise acoustic alignment. This module comprises a frozen CTC Head and a learnable feed-forward CTC Net. The input to this auxiliary module is drawn from the penultimate layer of the Adapter.
To balance training efficiency and performance trade-offs, the vocabulary of the CTC Head is aligned with that of the encoder, rather than the LLM. Since the CTC Head remains frozen during training, providing a meaningful initialization is essential.
To achieve this, we employ a "vocabulary adaptation technique" utilizing the LLM's embeddings. Specifically, when a token in the CTC vocabulary directly matches one in the LLM vocabulary, its corresponding embedding is reused. For tokens without direct matches, we segment them using the LLM tokenizer and compute the average of the resulting embeddings for initialization.
Pretrained Text-LLM Module
The LLM component of our system is initialized with the pre-trained weights of Qwen3-4B~\cite{yang2025qwen3}, a prominent open-source model that has demonstrated robust speech understanding capabilities. To further enhance its intrinsic text-level processing of Chinese dialects, we fine-tuned the base model prior to multimodal integration. This effective pre-fine-tuning mitigates the burden on the LLM during subsequent speech modality adaptation, thereby better preserving its reasoning and general intelligence capabilities.

\subsection{Draft Model}

In LLM-ASR, autoregressive decoding---where each token is generated via a full pass through a LLM---suffers from high latency, primarily constrained by VRAM bandwidth~\cite{wei2025specasr,leviathan2023speculative}. Speculative decoding addresses this by using a lightweight ``draft'' model to propose multiple candidate tokens at once, which are then verified in parallel by the target model (the LLM-ASR system). Under greedy decoding, the system retains the longest matching prefix, ensuring that the final output is identical to that of conventional autoregressive decoding with the target model. Thus, the acceleration incurs no loss in recognition accuracy. The degree of acceleration depends on the average number of accepted tokens per round (the ``acceptance length'') and the computational overhead of the drafting phase~\cite{huang2026domino,leviathan2023speculative}.

However, balancing draft quality with computational efficiency is challenging. Autoregressive drafting methods (e.g., EAGLE~\cite{li2024eagle}) generate tokens one by one---mimicking the target model's own generation process---which yields longer acceptance lengths but incurs high costs, as each of the $k$ drafted tokens requires a sequential forward pass through the draft network, including a full-vocabulary LM-head projection~\cite{huang2026domino} (e.g., 248,320 tokens for Qwen 3.5~\cite{qwen2026qwen35config}). Conversely, parallel drafting methods (e.g., DFlash~\cite{chen2026dflash}) generate an entire block of tokens in a single forward pass, offering low overhead; however, because each position within the block is predicted independently---lacking the necessary causal dependencies---the acceptance length suffers.

Domino decouples ``causal dependency modeling'' from the ``autoregressive draft execution'' process. It first uses a parallel drafting backbone to generate an initial distribution for an entire block, then employs a lightweight ``Domino head'' to apply low-rank residual corrections in the logit space, conditioned on the tokens already drafted in the prefix~\cite{huang2026domino}.

In this work, we apply this approach to an LLM-ASR system (Encoder + MoE adaptor + LLM). The draft model does not process audio directly; instead, it reads the intermediate-layer hidden states of the target model---which already incorporate acoustic information---thereby achieving the following:
\begin{enumerate}
    \item Parallel drafting of an entire block in a single forward pass, with latency that remains largely independent of the block length;
    \item Use of a lightweight GRU~\cite{cho2014learning} to process the drafted tokens, allowing subsequent positions to be aware of preceding results;
    \item Correction performed exclusively within a low-rank space, avoiding redundant full-scale calls to the LM head.
\end{enumerate}

\textbf{Training and Inference pipeline}

The system consists of a frozen target model and a trainable ``Domino'' draft model.

\begin{enumerate}
    \item \textbf{Target Model: LLM-ASR (frozen).}
    \begin{itemize}
        \item \textbf{Encoder:} Extracts acoustic feature sequences. \textbf{MoE Adaptor:} Comprises a ``SpeechRouter'' (soft router) and two ``experts,'' mapping acoustic features into the LLM's word-embedding space.
        \item \textbf{LLM:} A 32-layer model featuring a hybrid of linear and full attention, with a hidden dimension of 2560. The draft model utilizes only the hidden states from its intermediate layers, along with the frozen \texttt{embed\_tokens} and \texttt{lm\_head}.
    \end{itemize}

    \item \textbf{Domino Draft Model.}\cite{huang2026domino}
    \begin{itemize}
        \item \textbf{Target Context Features:} Hidden states from layers 3, 11, 19, 27, and 31 (0-indexed) of the target LLM are concatenated (resulting in a 12,800-dimensional vector) and compressed to 2560 dimensions via a linear layer.
        \item \textbf{Parallel Draft Backbone:} A 5-layer Transformer. The input block length is 16; the first position is the last verified token (the ``anchor''), while the remaining positions are filled with \texttt{MASK} tokens. Both the target context features and the intra-block features serve as keys/values~\cite{chen2026dflash}. Within the block, positions are mutually visible, while the context is visible only up to the anchor point. A single forward pass yields the hidden states ($H$) for the entire block; these are then passed through the frozen \texttt{lm\_head} to produce the base logits ($L_{\text{base}}$).
        \item \textbf{Domino Head:} A single-layer GRU~\cite{cho2014learning} (hidden dimension 1024) sequentially processes the word embeddings of the existing prefix tokens within the block to generate a causal state ($S$). $H$ and $S$ are concatenated and passed through a low-rank (256-dimensional) bottleneck and a SiLU activation~\cite{elfwing2018silu} to reach the vocabulary dimension, producing a residual ($\Delta L$). The final logits are calculated as $L = L_{\text{base}} + \Delta L$. For the first draft position, where the prefix consists only of the anchor, the base logits are used directly.
        \item \textbf{Logit-Space Correction:} Corrections are applied in the logit space rather than the hidden-state space~\cite{huang2026domino}; the latter would require re-processing the entire LM head for every causal update. In contrast, the logit-space approach only requires passing through the GRU and a low-rank projection---adding approximately 75 million parameters---while the full LM head is computed only once per block.
    \end{itemize}
\end{enumerate}

\begin{figure}[htbp]
    \centering
    \includegraphics[width=\linewidth]{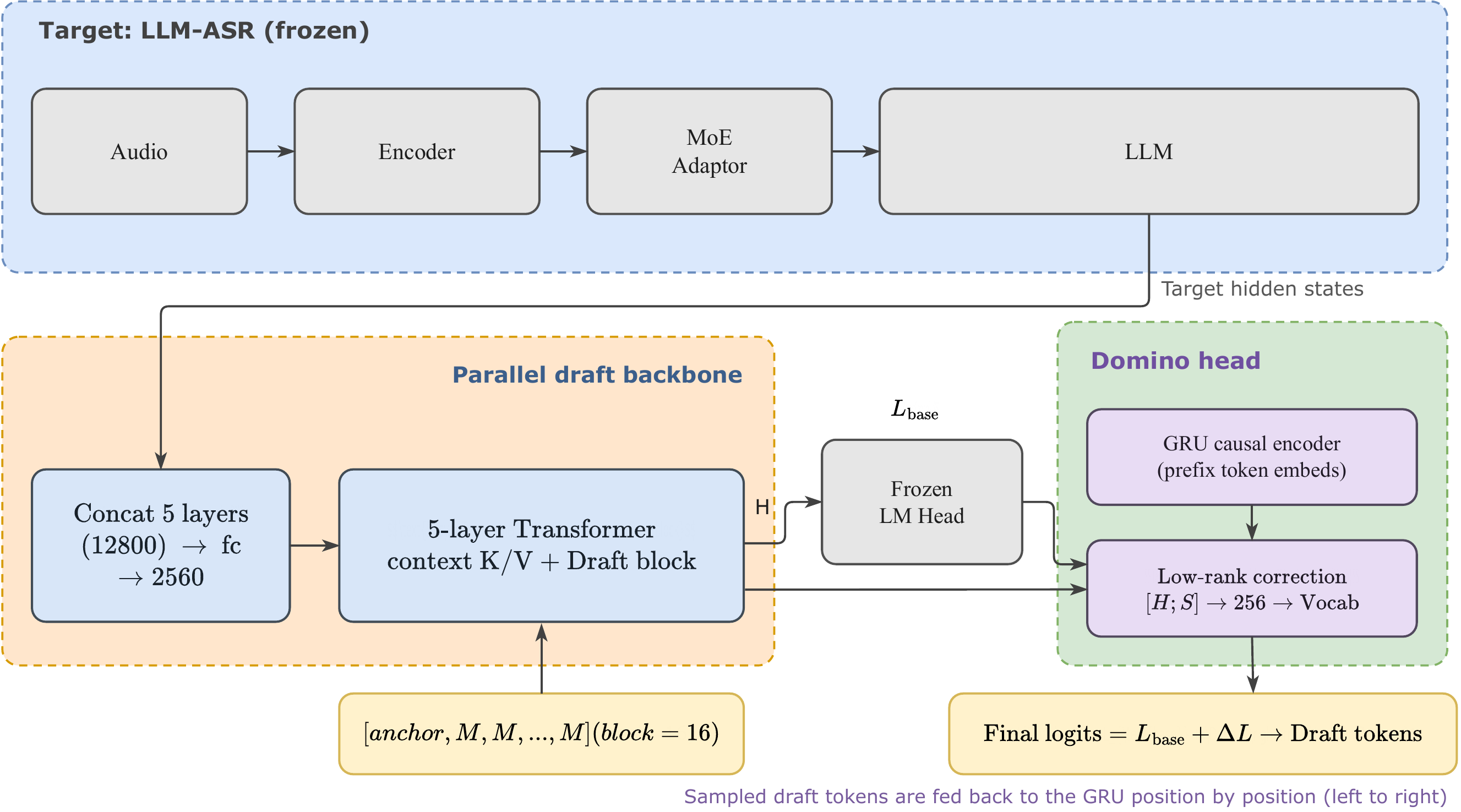}
    \caption{Overview of the Domino draft model training and inference pipeline.}
    \label{fig:domino_pipeline}
\end{figure}

The target model performs a forward pass to extract hidden states; the draft backbone executes a single forward pass to generate a full block of base logits; the Domino head then performs position-wise correction and sampling from left to right (involving only a GRU and a low-rank projection, incurring minimal overhead); the target model conducts a single parallel verification pass, accepts the longest matching prefix, and generates one additional token, which then serves as the input for the next round.

\subsection{Training Data}
\subsubsection{Stage 1}

In the first stage, our objectives are twofold: (1)~to achieve modality alignment between speech and text, and (2)~to establish the model's general speech intelligence by leveraging the textual intelligence inherent in the pre-trained Text-LLM. Compared with the massive scale and diversity of text LLM pre-training and post-training corpora, paired instruction--speech--text datasets for alignment training remain critically scarce. Relying on insufficient alignment data risks representation distribution shift and capability degradation (intelligence collapse). Inspired by BLSP and DeSTA, 
we propose \textbf{ReCoT} (\textit{Repeat, Continuation, and Think}), a data preparation pipeline for speech-to-text alignment pre-training in Stage~1 that preserves the backbone LLM's pre-trained capabilities.

\paragraph{The ReCoT Framework.}
In the ReCoT pipeline, raw audio--text pairs are partitioned in equal proportions across three complementary modes: \textbf{Repeat}, \textbf{Continuation}, and \textbf{Think}:
\begin{itemize}
    \item \textbf{Repeat:} We randomly sample an instruction from a predefined set of prompt templates representing ``repeat'' operations (e.g., ``\textit{Repeat the following text accurately, without any modifications.}''). This instruction is paired with the audio input and its ground-truth transcript, guiding the LLM to autoregressively generate the target output. For translation tasks, only the prompt template set is replaced accordingly.
    \item \textbf{Continuation:} Each sample is paired with a randomly selected instruction alongside its transcript to enable self-distilled QA. Specifically, we incorporate three instruction types: (1)~null instructions, where no explicit prompt is provided so the model naturally continues the sequence; (2)~fine-grained semantic instructions (e.g., counting characters or reversing the text) to enhance element-level understanding; and (3)~high-level semantic instructions (e.g., summarizing core intents) to retain global comprehension. This design preserves the model's pre-trained language capabilities while ensuring robust cross-modal alignment.
    \item \textbf{Think:} This mode reuses the prompt instructions from the Repeat and Continuation tasks, but differs fundamentally in its operational objective. Whereas Repeat and Continuation require generating the target text directly with zero reasoning overhead, the Think mode leverages internal chain-of-thought reasoning within the \texttt{<think>} block---typically involving verbatim reproduction, detail-level error correction, and self-verification---prior to generating the final output. This explicit reflection mechanism enforces stricter instruction compliance and substantially mitigates hallucinations.
\end{itemize}

Preliminary small-scale experiments reveal that these three self-distillation modes play complementary roles in speech-to-text alignment. The Repeat mode focuses on fine-grained phonetic and acoustic alignment, whereas the Continuation mode preserves the inherent reasoning capacity of the LLM backbone while boosting semantic-level alignment. Meanwhile, the Think mode leverages chain-of-thought trajectories to jointly reinforce fine-grained acoustic and coarse-grained semantic alignment, while its explicit prompt constraints further improve instruction compliance.

\paragraph{Dataset Composition and Preprocessing.}
Our foundational Stage~1 dataset comprises 280,000 hours of in-house general automatic speech recognition (ASR) data covering Mandarin Chinese, Chinese dialects, and English. First, the open-sourced Qwen3.8-27B model was utilized to perform Inverse Text Normalization (ITN) and punctuation insertion on the raw transcriptions. To guarantee accuracy, the outputs were cross-validated against an in-house ITN engine, keeping only mutually agreed-upon segmentations and transcripts. This curated corpus was then processed using our ReCoT framework. Furthermore, to enhance coverage of long-form audio and support our target recognition and dialect translation tasks, we augmented the training set with three supplementary subsets: 150,000 hours of long-form recognition audio (15--60 seconds in duration) formatted with the Repeat task, 40,000 hours of dialect translation data, and 10,000 hours of English translation data formatted with the Translation task.

\subsubsection{Stage 2}

In the second stage, we fine-tune both the adapter and the LLM backbone to pursue peak performance across tasks within the Semantic Reformulation level of the Generative Speech Recognition (GSR) domain. To this end, we performed structured data curation on the speech corpora.

\paragraph{Data Curation Pipeline.}
The Stage~2 data curation pipeline comprises four key steps:
\begin{itemize}
    \item \textbf{ITN and Punctuation Processing:} Consistent with the Stage~1 pipeline, all text transcripts underwent Inverse Text Normalization (ITN) and punctuation insertion.
    \item \textbf{Disfluency Removal:} For Mandarin and English speech audio, the open-sourced Qwen3-Next-80B-A3B and TeleAI LLMs were employed to filter out disfluencies (e.g., hesitations, repetitions, and fillers) from the transcriptions.
    \item \textbf{Mandarin Translation for Dialects:} For dialectal speech audio, transcripts were translated into Mandarin using an in-house neural machine translation model and the Qwen3.8-27B model, whereas human-labeled transcriptions were preserved directly where applicable.
    \item \textbf{Contextual Feature Synthesis:} For all samples, we prompted large language models (Qwen3.8-27B and TeleAI LLM) to synthesize three categories of contextual prompts from the transcriptions: entity terms, scenario descriptions, and preceding dialogue history (allowing empty fields when non-applicable). To simulate realistic noisy hotword conditions, entity terms were perturbed at both the character and word levels: at the character level, original entity terms were replaced with random homophones at a 25\% rate; at the word level, negative entity terms were introduced using a customized Aho--Corasick (AC) tree at a 25\% rate; additionally, 0--2 unrelated entities were randomly inserted. For scenario descriptions and preceding dialogue history, synthetic content was superseded by real annotations whenever ground-truth context was available.
\end{itemize}

\paragraph{Dataset Composition.}
In this stage, we reused the 280,000 hours of proprietary general ASR data and the 150,000 hours of long-form audio data introduced in Stage~1. To specifically enhance the model's dialectal proficiency, we further incorporated approximately 100,000 hours of dedicated Chinese dialect data.

\subsubsection{Stage 3: Reverse Hard-Case Mining}

The SFT model already performs well on most SFT samples, so training directly on the full SFT data would drive within-group reward variance toward zero. We therefore define the training distribution by the model's own failures:
\begin{enumerate}
    \item \textbf{Full-corpus inference and scoring:} greedily decode the entire SFT corpus with the SFT model and compute the four-dimensional reward.
    \item \textbf{Hard-case selection:} any sample short of full marks is a hard case, giving $\approx$60.38M ($\approx$74.18\%) coarsely selected cases, $\approx$45.64M after cleaning;
    \item \textbf{Per-mille selection:} focus on hotword/format failures ($\text{hotword\_f1} < 1$ or $\text{format\_ok} < 1$), sort ascending by $0.5 \cdot \text{hotword\_f1} + 0.5 \cdot \text{format\_ok}$, and keep the lowest 0.2\% or 0.5\textperthousand---$\approx$91,275 and 228,188 samples;
    \item \textbf{Post-processing cleaning (answer filtering):} a lightweight LLM judge classifies each $(\text{ref\_asr}, \text{ref\_post})$ pair as \texttt{SMOOTH}/\texttt{REPLY}/\texttt{META}/\texttt{GARBAGE}, keeping only \texttt{SMOOTH}, retaining 78,267 (85.75\%) and 201,122 (88.14\%) samples respectively.
\end{enumerate}

\subsection{Training Procedure}
\subsubsection{Stage 1: GSR Pretraining}

Original large language models perform poorly on dialect-to-Mandarin translation tasks, showing notable deficiencies in dialect comprehension and transference. So, in the first stage, we fine-tune the base LLM model using Low-Rank Adaptation (LoRA) with a specifically proportioned mixture of fine-tuning data, aiming to substantially enhance its dialect translation capability while keeping the model's original general intelligence largely intact.
We construct approximately 3.58 million training samples, comprising roughly 3 million dialect translation samples, about 10,000 text-repeat samples, approximately 160,000 English general-purpose samples, about 370,000 Chinese and Chinese-English general-purpose samples, and roughly 60,000 multi-turn dialogue samples. The token ratio of dialect translation data to general-purpose data is approximately 1:2. The general-purpose data pairs are obtained via self-distillation on the Infinity-Instruct corpus, serving to maintain general capabilities and stabilize the internal representation space. All data contain no thinking segments, and experiments show that fine-tuning at the current data scale does not affect the base model's thinking capability. 
On the other hand, the encoder is trained independently on the complete 300,000-hour ASR dataset.
And then, based on the "ReCoT" data which we discribed in data section, we freeze both the encoder and the text-based LLM backbone, fine-tuning only the adapter module. The adapter module receives feedback from three sources: the primary text-based LLM loss , an auxiliary Connectionist Temporal Classification (CTC) loss, and an auxiliary mixture-of-experts loss. The precise optimization objective is formulated as:
\begin{equation}
    \mathcal{L} = \mathcal{L}{\text{llm}} + 0.1 \times \mathcal{L}{\text{ctc}} + \mathcal{L}{\text{moe-aux}}. 
\end{equation}

\subsubsection{Stage 2: Xing-Audio4.0-ASR Structed Post-training}
In the second stage, we finetune both the adapter and the LLM backbone with the same training criterion as  to pursue peak performance across tasks within the Generative Speech Recognition (GSR) domain. These tasks encompass inverse text normalization (ITN), punctuation restoration, standard speech recognition, disfluency removal (text smoothing), translation, and context-enhanced recognition. All tasks purpose are constructed in a unified self-defined instruction. Specifically, the instruction template is shown as follows.
During training, for the Mandarin and English speech audio, the corresponding transcription and disfluency removal transcription are used. for the dialect speech audio, the corresponding transcription and translation text are employed. Then, each of the three contextual types data is applied with a probability of 50\% for each sample.

\subsubsection{Stage 3: A Four-Dimensional Verifiable Reward}
The reward design follows three principles: the accuracy terms supply a dense signal through continuous $1 - \text{CER}$ (avoiding vanishing within-group gradients); text is normalized before computation~\cite{ye2026codeswitchedasr} and format is decoupled from content~\cite{guo2025deepseekr1} (hack resistance); and format compliance is an independent gated term. The reward is a four-dimensional weighted sum:
\[
R = 0.3 \cdot \text{asr\_acc} + 0.3 \cdot \text{ast\_acc} + 0.2 \cdot \text{hotword\_f1} + 0.2 \cdot \text{format\_ok}
\]
\begin{itemize}
    \item \textbf{Transcription accuracy \texttt{asr\_acc} (0.3):} $\text{asr\_acc} = 1 - \min(\text{CER}(y_{\text{asr}}, y_{\text{asr}}^\star), 1)$, scoring 0 when \texttt{<asr>} is empty.
    \item \textbf{Post-processing accuracy \texttt{ast\_acc} (0.3):} the same construction applied to the \texttt{<post>} field against the annotated post-processed text.
    \item \textbf{Hotword F1 \texttt{hotword\_f1} (0.2):} a ``dual-hotword'' mechanism. \texttt{hotwords\_lab} holds clean hotwords verified to appear in the reference; \texttt{hotwords\_ctx} holds noisy candidates in the prompt~\cite{hou2025biaswords}. When \texttt{lab} is non-empty, precision is identically 1 and F1 degenerates to $F_1 = 2r/(1+r)$ over recall $r$, scoring 0 if nothing is hit. When \texttt{lab} is empty but \texttt{ctx} is non-empty, spurious recall is detected, scoring 0 if any candidate is emitted and full credit otherwise; Case~(3): both empty gives full credit. Traditional-to-Simplified conversion is applied before matching.
    \item \textbf{Format compliance \texttt{format\_ok} (0.2):} scores 1 if and only if the output parses as the agreed XML with a non-empty \texttt{<asr>}, and 0 otherwise. A format violation also zeroes \texttt{asr\_acc}, losing up to about 0.5 of the reward.
\end{itemize}
All components lie in $[0, 1]$.

\textbf{Domino Draft Model Training}

Offline training is employed: First, a forward pass is performed using the LLM-ASR model to save the token sequences, loss masks (set to 1 only for the response text), and the aforementioned hidden states from 5 specific layers. During training, only the frozen \texttt{embed\_tokens} and \texttt{lm\_head} are kept in memory on each GPU.

\begin{enumerate}
    \item \textbf{Block-parallel training:}~\cite{chen2026dflash} For each sequence, up to 256 anchor points are randomly selected. Each anchor point defines a ``draft block'' of length 16, with the training objective being the prediction of the actual ground-truth tokens that follow each anchor. These blocks are trained in parallel and remain mutually invisible.
    \item \textbf{Teacher forcing:} The GRU consumes ground-truth tokens rather than tokens generated by the draft model itself. Relying on self-generated prefixes---which are often noisy during the early stages of training---can lead the model to learn mappings that do not exist in the actual data. Furthermore, since a draft token is only accepted if all preceding tokens are correct, corrections are only meaningful when the prefix is accurate; using ground-truth prefixes ensures the model focuses precisely on this valid context~\cite{huang2026domino}.
    \item \textbf{Base-anchored curriculum:}~\cite{huang2026domino} If the GRU is provided with ``clean'' (ground-truth) prefixes during training and only the final loss is optimized, the correction branch may effectively bypass the backbone, causing the base distribution to weaken. To prevent this, both the base logits and the final logits are supervised:
    \[
    L = (1 - \lambda_t) \cdot L_{\text{final}} + \lambda_t \cdot L_{\text{base}}
    \]
    The hyperparameter $\lambda_t$ decays linearly from 1 to 0 during training, allowing the backbone to first develop a robust base distribution before gradually shifting the correction responsibility to the ``Domino head.'' Both loss components are weighted by an exponential decay factor, $\exp(-k/\gamma)$~\cite{chen2026dflash,huang2026domino} (where $\gamma = 7$), based on the token's position within the block, thereby prioritizing earlier positions.
    \item \textbf{Training configuration:} The backbone and the Domino head are trainable, while all other components remain frozen. We use the AdamW optimizer~\cite{loshchilov2019adamw} with a learning rate of $6 \times 10^{-4}$, a cosine decay schedule~\cite{loshchilov2017sgdr}, a 4\% warmup period, and gradient clipping set to 1.0. The training is conducted across 8 GPUs with a batch size of 4 per GPU, using \texttt{bf16} precision, for a total of 3 epochs.
\end{enumerate}

\begin{table}[htbp]
    \centering
    \caption{Evaluation results (speedup / acceptance length) of GSR-domino across test sets.}
    \label{tab:gsr_domino_results}
    \resizebox{\linewidth}{!}{%
    \begin{tabular}{lccccccc}
        \toprule
        & \textbf{testnet} & \textbf{testmeeting} & \textbf{short1} & \textbf{short2} & \textbf{short3} & \textbf{long1} & \textbf{long2} \\
        \midrule
        GSR-domino & 7.609$\times$/11.031 & 6.693$\times$/9.763 & 7.750$\times$/11.319 & 7.977$\times$/11.652 & 4.422$\times$/6.973 & 5.184$\times$/7.458 & 3.673$\times$/5.584 \\
        \bottomrule
    \end{tabular}%
    }
\end{table}

\section{Evaluation Setup}
\subsection{Evaluation Objectives and Design Principles}
The primary objective of traditional Automatic Speech Recognition (ASR) systems is to convert input speech into its corresponding text. Accordingly, their evaluation mainly focuses on the accuracy of recognizing spoken content, typically using Character Error Rate (CER) and Word Error Rate (WER) as the core evaluation metrics. These metrics measure transcription errors at the character or word level by calculating the edit distance between the recognition output and the reference text, effectively reflecting the fundamental recognition capabilities of traditional ASR systems. However, with the deep integration of Large Language Models (LLMs) and speech technologies, speech recognition models are gradually evolving from a transcription-centric paradigm toward Generative Speech Recognition (GSR), which offers enhanced capabilities in contextual understanding, cross-lingual conversion, and text organization.

LLM-based speech recognition models are expected not only to accurately recognize linguistic content in speech but also to leverage contextual information to handle proper nouns, domain-specific terminology, and ambiguous expressions. They can further convert dialectal speech into standardized language text and perform normalization, fluency enhancement, and structural reorganization of spoken content according to different application scenarios. For long-form and multi-party audio, models must also establish cross-segment information dependencies, distinguish speakers, and track conversational turn states. These capabilities extend the application boundaries of speech recognition technology while introducing new requirements for existing evaluation frameworks.

Traditional CER/WER metrics primarily measure surface-level differences between generated outputs and reference texts, making them insufficient for comprehensively evaluating the aforementioned generative capabilities. For example, in dialectal speech translation tasks, a model may correctly understand the original speech and generate a semantically accurate Mandarin expression, yet receive a substantial edit-distance penalty due to differences from the word-by-word reference transcription. Similarly, in text refinement tasks, a model may reasonably remove redundant repetitions and repair incomplete spoken sentences, producing clearer and more coherent text without necessarily achieving lower CER/WER scores. Furthermore, relying solely on text edit distance makes it difficult to adequately identify factual errors, omissions of critical information, and content generated without sufficient grounding in the audio. Therefore, traditional ASR evaluation metrics alone are no longer sufficient to comprehensively assess the overall capabilities of GSR models.

To address these limitations, we adopt the \textbf{GSREval benchmark}~\cite{wang2026transcription}, a multidimensional evaluation framework specifically designed for Generative Speech Recognition, as the foundation of our evaluation protocol. We supplement it with additional public benchmarks and internal telecommunications corpora to comprehensively evaluate Xing-Audio4.0-ASR. On the one hand, traditional edit-distance metrics such as WER and CER are retained to systematically assess basic and multi-dialectal recognition accuracy across different languages, acoustic channels, and input conditions. On the other hand, to assess the distinctive generative and structuring capabilities of Xing-Audio4.0-ASR, our evaluation protocol covers Automatic Speech Translation (AST) for dialectal speech, smart text summarization (refinement), contextual awareness and utilization, speaker diarization, and turn state detection, with particular attention paid to the consistency between generated outputs and the original audio.

\subsection{Task Taxonomy of the GSREval benchmark}
To comprehensively evaluate the overall capabilities of GSR models, our evaluation extends conventional ASR assessment across six core task categories:
\begin{itemize}
    \item \textbf{Basic and Multi-Dialect Speech Recognition:} Evaluates fundamental verbatim transcription accuracy across general Chinese and English scenarios, narrow-band telephone channels, and diverse Chinese dialects.
    \item \textbf{Dialectal Speech Translation:} Evaluates semantic-level cross-dialectal translation from regional dialects into standardized Mandarin.
    \item \textbf{Smart Text Summarization (Refinement):} Evaluates semantic reformulation capabilities, including disfluency removal, smoothing, and structural organization while preserving semantic fidelity.
    \item \textbf{Contextual Awareness and Utilization:} Evaluates the model's ability to leverage external context---such as hotwords, long-form history, dialogue turns, and domain metadata---to improve entity recognition and overall accuracy.
    \item \textbf{Speaker Diarization:} Evaluates speech-grounded multi-speaker structuring by jointly measuring speaker attribution and transcription accuracy in multi-party meetings and telephone conversations.
    \item \textbf{Turn State Detection:} Evaluates real-time conversational endpointing and turn-taking prediction across Mandarin, English, and dialectal dialogue scenarios.
\end{itemize}

\subsection{Test Set Construction and Data Statistics}
To comprehensively evaluate the overall capabilities of Xing-Audio4.0-ASR across different scenarios and tasks, we construct an evaluation suite combining the GSREval enchmark~\cite{wang2026transcription}, additional publicly available benchmarks, and internal business datasets. This design balances standardized comparisons against third-party APIs under established benchmarks with application-oriented validation under realistic telecommunications deployment conditions.

Publicly available datasets are primarily used to evaluate model performance on established benchmarks and ensure fair comparisons with competing models, whereas internal business datasets complement these resources by capturing authentic speech distributions, regional accents, and acoustic channel characteristics from real-world telecommunications scenarios. Depending on the characteristics of each task, reference quality is ensured through manual annotation, human translation, and reference transcription verification. Specifically, the evaluation datasets for each task are organized as follows:

\begin{itemize}
    \item \textbf{General Chinese and English ASR Test Sets:} We select two representative public benchmarks, \texttt{Test\_Meeting} (from WenetSpeech)~\cite{zhang2022wenetspeech} and \texttt{LibriSpeech\_Clean}~\cite{panayotov2015librispeech}, covering open-domain meeting discussions and clean English read speech.

    \item \textbf{Telephone Channel ASR Test Sets:} We construct an evaluation suite of four datasets, comprising two public benchmarks and two internal telecommunications corpora:
    \begin{itemize}
        \item \textit{HKUST:} A standard Mandarin telephone speech corpus (LDC2005S15 / LDC2005T32)~\cite{fung2005hkustspeech,fung2005hkusttranscript} recorded at an 8\,kHz sampling rate with 8-bit A-law encoding and separate channels per speaker.
        \item \textit{BABEL Cantonese:} The IARPA Babel Cantonese Language Pack (\texttt{IARPA-babel101b-v0.4c})~\cite{andrus2016babelcantonese}, provided in SPHERE format at an 8\,kHz sampling rate with 8-bit A-law encoding, widely used in NIST OpenASR/OpenKWS for narrowband telephone speech.
        \item \textit{Mandarin Telephone Conversation (Mandarin TC):} An internal customer-service telephone speech test set (6--8\,kHz sampling rate) characterized by spontaneous speech, variable speaking rates, and complex acoustic conditions.
        \item \textit{Dialectal Telephone Conversation (Dialect TC):} An internal dialectal customer-service telephone test set (6--8\,kHz sampling rate) covering diverse regional accents, dialect-specific vocabulary, and Mandarin--dialect code-switching under low-SNR conditions.
    \end{itemize}

    \item \textbf{Multi-Dialect Speech Recognition Test Sets:}
    \begin{itemize}
        \item \textit{Public Benchmarks:} \texttt{GigaSpeechBench} (covering six non-Mandarin dialects: Xiang, Jin, Gan, Min, Yue, and Wu)~\cite{tu2026gigaspeechbench}, the dialect subsets of WenetSpeech (\texttt{WenetSpeech-Wu}~\cite{wang2026wenetspeech}, \texttt{WenetSpeech-Chuan} [Chuan-E, Chuan-H]~\cite{dai2026wenetspeech}, and \texttt{WenetSpeech-Yue} [Yue-S, Yue-L])~\cite{li2026wenetspeech}, and the \texttt{ChinaVoices} Challenge test set~\cite{liao2026summary}.
        \item \textit{Internal Business Test Sets:} Eight scenario-specific dialectal corpora collected from real-world deployments, comprising \textit{Zhongshan Cantonese}, \textit{Hakka Dialogue}, \textit{Chaoshan Dialogue}, \textit{Sichuan Meeting}, \textit{Guizhou Meeting}, \textit{Hunan Dialogue}, \textit{Hunan Meeting}, and \textit{Shandong Dialogue}.
    \end{itemize}

    \item \textbf{Dialectal Speech Translation Test Sets:}
    \begin{itemize}
        \item \textit{Public Benchmarks:} 1,000 audio samples each selected from the \texttt{WenetSpeech-Chuan}~\cite{dai2026wenetspeech} and \texttt{WenetSpeech-Yue}~\cite{li2026wenetspeech} test sets with manually annotated Mandarin translations, along with the AST test set of \texttt{WenetSpeech-Wu}~\cite{wang2026wenetspeech}.
        \item \textit{Internal Business Test Sets:} Three internal dialectal translation benchmarks covering Minnan and Cantonese scenarios, namely \textit{Min AST}, \textit{Yue Dialogue}, and \textit{Yue TC}.
    \end{itemize}

    \item \textbf{Smart Text Summarization (Refinement) Test Sets:} We evaluate text refinement and smoothing capabilities on \texttt{Test\_Meeting}~\cite{zhang2022wenetspeech}.

    \item \textbf{Contextual Awareness and Utilization Test Sets:} We use the public \texttt{ContextASR} benchmark~\cite{wang2025contextasr}(evaluated under No-Context, Coarse-Context, and Fine-Context settings) and the \texttt{GSR-PACE} test set~\cite{wang2026transcription}from GSREval (evaluated across No-Context, Long-Context, Hotwords, Dialogue, and Domain strategies).

    \item \textbf{Speaker Diarization Test Sets:} We evaluate multi-speaker transcription and diarization on three public Chinese meeting corpora: \texttt{AISHELL-4}~\cite{fu2021aishell}, \texttt{AliMeeting}~\cite{yu2022m2met}, and \texttt{RAMC}~\cite{yang2022open}, as well as three telephone-channel test sets: \textit{CallHome}~\cite{ldc2008callhome}, \textit{Hunan Test} (internal), and \textit{Sichuan Test} (internal).

    \item \textbf{Turn State Detection Test Sets:} We employ the public fine-grained benchmarks \texttt{EasyTurn-ZH} (Complete, Incomplete, Backchannel, Interrupt) and \texttt{EasyTurn-EN} (Complete, Incomplete)~\cite{li2026easy}, supplemented by three real-world media and dialectal test sets covering \textit{Media}, \textit{Cantonese}, and \textit{Shanghainese}.
\end{itemize}

\subsection{Evaluation Metrics}
Considering the diverse objectives across tasks in the GSREval benchmark, we adopt a unified evaluation protocol combining traditional edit-distance metrics, LLM-based generative quality assessments, and structuring/interaction accuracy metrics:

\paragraph{Basic and Multi-Dialect Speech Recognition.}
Word Error Rate (WER) and Character Error Rate (CER) are used as the primary metrics to evaluate verbatim transcription accuracy. They measure the minimum number of substitutions, deletions, and insertions required to transform the model output into the reference transcription, normalized by the total length of the reference.

\paragraph{Dialectal Speech Translation.}
We combine standard surface-level \textbf{BLEU} scores with two LLM-based evaluation metrics: (1)~the consistency scoring method from the Qwen-Audio-3.1-ASR technical report using Qwen3.8 (\textbf{Qwen}), which verifies whether translated Mandarin content remains faithfully grounded in the source dialectal audio; and (2)~the multi-dimensional LLM rating protocol from GSREval using DeepSeek (\textbf{DS}), assessing semantic accuracy, completeness, and fluency.

\paragraph{Smart Text Summarization (Refinement).}
An LLM-as-a-Judge protocol (scored on a 0--5 scale) is adopted to evaluate refined transcriptions across three dimensions---\textbf{Fidelity} (semantic faithfulness to the source speech), \textbf{Fluency}, and \textbf{Readability}---along with their overall \textbf{Average} score. This evaluates whether the model enhances clarity and structure without introducing unsupported semantic distortions.

\paragraph{Contextual Awareness and Utilization.}
We employ overall \textbf{WER} alongside two entity-centric metrics: Named Entity Word Error Rate (\textbf{NE-WER}) and Named Entity False Negative Rate (\textbf{NE-FNR}). While WER measures overall transcription accuracy, NE-WER and NE-FNR specifically quantify recognition accuracy and omission rates on named entities, capturing the effectiveness of different contextual cues.

\paragraph{Speaker Diarization.}
We adopt Diarization Error Rate (\textbf{DER}) and Time-constrained minimum-Permutation Word Error Rate (\textbf{tcpWER})~\cite{von2023meeteval,von2025word}. DER measures speaker segmentation and attribution errors, whereas tcpWER jointly evaluates speaker attribution and speech recognition errors for a holistic assessment of speaker-attributed transcription.

\paragraph{Turn State Detection.}
We report Turn Detection Accuracy (\textbf{ACC}, \%), measuring classification accuracy across turn-taking states (e.g., \texttt{<complete>}, \texttt{<incomplete>}, backchannel, and interruption) against human annotations.

\section{Capability Evaluation of Xing-Audio4.0-ASR}
\subsection{Basic Speech Recognition Performance}

\subsubsection{ASR Performance}

a. General Chinese and English ASR Scenario

General Chinese-English speech recognition is a fundamental capability of ASR models and an important scenario for evaluating their generalization ability, robustness, and practical applicability. Unlike speech recognition in specific domains or under fixed corpus conditions, speech inputs in general-purpose scenarios are highly open-ended and diverse. They cover a wide range of content types, including daily conversations, news broadcasts, meeting discussions, and knowledge-based presentations, involving different speakers, speaking rates, accents, and recording environments.

\begin{table}[]
\centering
\small
\setlength{\tabcolsep}{4pt}
\renewcommand{\arraystretch}{1.2}
\caption{WER Comparison Across Different Test Sets (\%).}
\label{tab:table2}
\begin{tabular}{lcccccc}
\toprule
Model &
\makecell{Test\\Meeting} &
\makecell{LibriSpeech\\Clean} &
BABEL &
HKUST &
\makecell{Dialect\\TC} &
\makecell{Mandarin\\TC} \\
\midrule
Qwen-Audio-3.1-ASR-Flash         & \textbf{2.68} & 1.96 & 29.77 & 13.39 & 20.11 & 13.57 \\
Qwen-Audio-3.1-ASR-Flash-Msg & 2.98 & \textbf{1.44} & 34.22 & 13.59 & 24.73 & 12.71 \\
Doubao Audio Recognition 2.0    & 5.47 & 3.07 & 54.14 & 13.53 & 17.55 & 14.89 \\
Hy-ASR-3.0-preview               & 5.67 & 1.49 & 28.70 & \textbf{12.38} & 65.10 & 14.89 \\
Qwen3-ASR-1.7B                   & 5.86 & 1.90 & 43.04 & 14.08 & 11.90 & 17.93 \\
Xing-Audio4.0-ASR API            & 4.28 & 2.30 & \textbf{24.54} & 13.39 & \textbf{10.19} & \textbf{6.71} \\
\bottomrule
\end{tabular}
\end{table}

b. Telephone Channel ASR Scenario

The telephone channel has long been one of the most important application scenarios for ASR systems in the telecommunications industry. It represents a typical and challenging speech recognition scenario and is also an area in which we have accumulated extensive experience and continuously refined our technical capabilities. Compared with close-talk and high-fidelity recordings, telephone speech is typically affected by narrowband transmission, channel distortion, background noise, and codec artifacts, resulting in restricted speech bandwidth and degraded acoustic information.

Meanwhile, telephone conversations exhibit strong characteristics of natural human interaction. Speakers tend to express themselves spontaneously, with prominent colloquial features, including incomplete sentences, variations in speaking rate, repetitions, pauses, and self-corrections. In addition, real-world telephone speech frequently involves dialectal accents, regional pronunciation variations, and code-switching between Chinese and English. These characteristics impose higher requirements on the model’s acoustic modeling, pronunciation adaptation, and language understanding capabilities.

Leveraging our long-term accumulation of telephone speech data, continuous model training, and optimization for real-world business scenarios, we have established substantial technical expertise in narrowband speech recognition, adaptation to complex accents, and recognition of spontaneous and non-standard spoken language.

Table~\ref{tab:table2} shows that the Xing-Audio4.0-ASR API achieves performance comparable to leading industry APIs in general Chinese-English ASR scenarios, while demonstrating certain advantages in telephone channel speech recognition.

Specifically, Xing-Audio4.0-ASR API achieves the best performance on the BABEL test set. On the HKUST test set, its performance is slightly below that of the Hunyuan API, while remaining broadly comparable to Doubao API and Qwen-Audio-3.1. On the internal telephone channel test sets, Xing-Audio4.0-ASR API demonstrates a clear performance advantage over other leading industry APIs, highlighting its strong capabilities in narrowband telephone speech recognition and robustness under real-world telecommunications conditions.

\subsubsection{Multidialect ASR}
Dialectal speech recognition is an important distinctive capability of ASR models and a key scenario for evaluating the practical applicability of Chinese ASR systems. Compared with Mandarin speech recognition, dialectal speech recognition involves a wider range of dialect-specific vocabulary, as well as substantial variations in pronunciation and grammatical structures across different dialects. As a result, dialect recognition has long been an important focus of research and development in the telecommunications industry.

In 2024, we took the lead in proposing a unified multi-dialect ASR model capable of recognizing multiple Chinese dialects within a single model, which we refer to as an ultra-multi-dialect ASR model. Since then, we have continuously refined and optimized this approach. We have also observed growing interest in dialectal speech recognition across the industry in recent years, accompanied by the emergence of various dialect recognition benchmarks, datasets, and evaluation challenges.

To comprehensively evaluate dialectal ASR capabilities, we select several representative public test sets, including GigaSpeechBench, which covers six non-Mandarin dialects; the test sets of WenetSpeech-Chuan, WenetSpeech-Yue, and WenetSpeech-Wu; and the ChinaVoices Challenge test set, ChinaVoices. In addition, we evaluate our models on internal dialectal speech test sets collected from China Telecom’s real-world business scenarios, covering general-purpose conversations, meetings, and other application scenarios.

\begin{figure}[!htbp]
	\centering
	\includegraphics[width=1\linewidth]{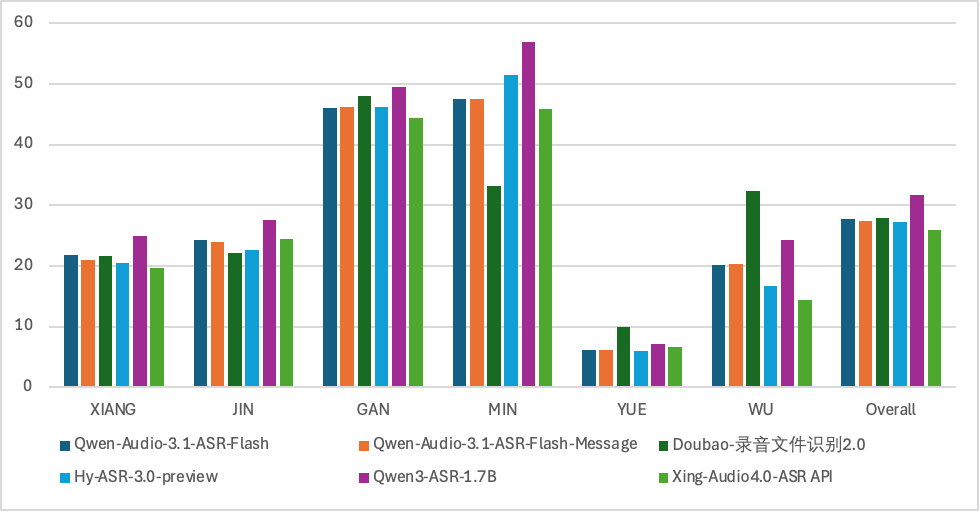} 
        \vspace{-1em}
	\caption{CER (\%) of compared APIs on GiGaSpeechBench dialect groups. Lower is better.}
	\label{fig:3}
\end{figure}

\begin{figure}[!htbp]
	\centering
	\includegraphics[width=1\linewidth]{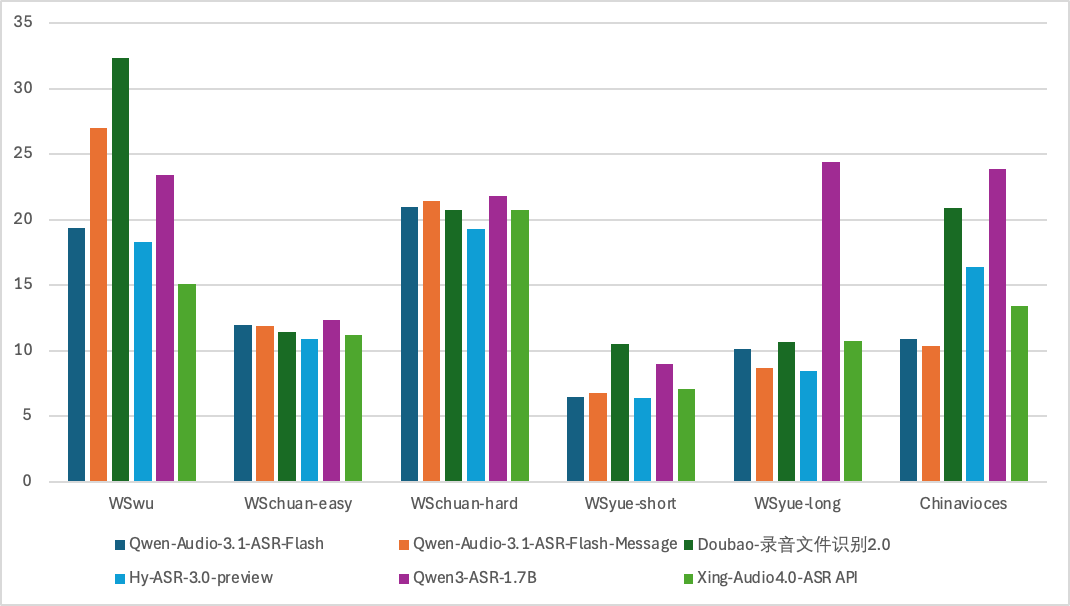} 
        \vspace{-1em}
	\caption{CER (\%) of compared APIs on WenetSpeech dialect subsets and ChinaVoices.}
	\label{fig:4}
\end{figure}

The results in Figure~\ref{fig:3} and Figure~\ref{fig:4} show that Xing-Audio4.0-ASR API achieves overall dialectal speech recognition accuracy on public test sets that is either better than or broadly comparable to that of Doubao API, Qwen-Audio-3.1 API, and Hunyuan API. On the internal test sets shown in Table~\ref{tab:table3}, Xing-Audio4.0-ASR API demonstrates a more pronounced performance advantage over these competing APIs.

\begin{table}[t]
\centering
\small
\setlength{\tabcolsep}{0.8pt}
\renewcommand{\arraystretch}{1.2}
\caption{WER Results on Internal Test Sets (\%).}
\label{tab:table3}
\begin{tabular}{lcccccccc}
\toprule
Model &
\makecell{Zhongshan\\Cantonese} &
\makecell{Hakka\\Dialogue} &
\makecell{Chaoshan\\Dialogue} &
\makecell{Sichuan\\Meeting} &
\makecell{Guizhou\\Meeting} &
\makecell{Hunan\\Dialogue} &
\makecell{Hunan\\Meeting} &
\makecell{Shandong\\Dialogue} \\
\midrule
Qwen-Audio-3.1-ASR-Flash         & 19.53 & 26.97 & 34.47 & 12.27 & 15.18 & 25.54 & 15.69 & 15.46 \\
Qwen-Audio-3.1-ASR-Flash-Msg & 22.11 & 14.20 & 19.17 & 12.42 & 16.08 & 21.49 & 11.00 & 15.98 \\
Doubao Audio Recognition 2.0    & 25.87 & 41.48 & 63.09 & 12.00 & 14.43 & 32.55 & 12.62 & 14.94 \\
Hy-ASR-3.0-preview               & 32.61 & 18.50 & 18.65 & 12.32 & 14.39 & 31.05 & 9.73  & 15.23 \\
Qwen3-ASR-1.7B                   & 20.51 & 54.61 & 53.06 & 14.59 & 15.93 & 37.01 & 24.68 & 15.78 \\
Xing-Audio4.0-ASR API            & \textbf{17.07} & \textbf{10.08} & \textbf{12.80} & \textbf{9.27} & \textbf{12.72} & \textbf{16.99} & \textbf{8.05} & \textbf{10.54} \\
\bottomrule
\end{tabular}
\end{table}


\subsection{Evaluation of GSR-specific Capabilities}

\begin{table}[t]
\centering
\small
\setlength{\tabcolsep}{2.5pt}
\renewcommand{\arraystretch}{1.2}
\caption{Capability Coverage of the Evaluated ASR APIs.}
\label{tab:asr_api_capabilities}
\begin{tabular}{lccccc}
\toprule
\textbf{ASR API} &
\textbf{Dialect} &
\textbf{Smart\_Text} &
\textbf{Context} &
\textbf{Diarization} &
\textbf{Turn\_State} \\
\midrule
Xing-Audio 4.0-ASR API       & \checkmark & \checkmark & \checkmark & \checkmark & \checkmark \\
Qwen-Audio 3.1-ASR     & \checkmark & \checkmark & \checkmark & \checkmark & \checkmark \\
Doubao Audio Recognition 2.0 & $\times$   & \checkmark & \checkmark & \checkmark & $\times$ \\
Hy-ASR-3.0-preview           & $\times$   & $\times$   & \checkmark & $\times$   & $\times$ \\
\bottomrule
\end{tabular}
\end{table}

\subsubsection{Dialectal Speech Translation}
Alongside dialectal speech recognition, dialectal speech translation is another important task at the semantic reformulation level of Generative Speech Recognition (GSR). However, publicly available datasets for dialectal speech translation remain relatively scarce. To address this limitation, we manually translate 1,000 audio samples from each of the WenetSpeech-Chuan and WenetSpeech-Yue test sets. We also include the AST test set of WenetSpeech-Wu, as well as internal dialectal speech translation test sets covering Cantonese and Minnan, for comparative evaluation.

In addition to BLEU, a widely used metric for machine translation, we adopt two complementary evaluation approaches: the consistency scoring method described in the Qwen-Audio-3.1-ASR technical report and the LLM-based evaluation method introduced in the GSREval benchmark. The corresponding evaluation protocols and scoring methods will also be released as part of this open-source release.

\begin{figure}[!htbp]
	\centering
	\includegraphics[width=1\linewidth]{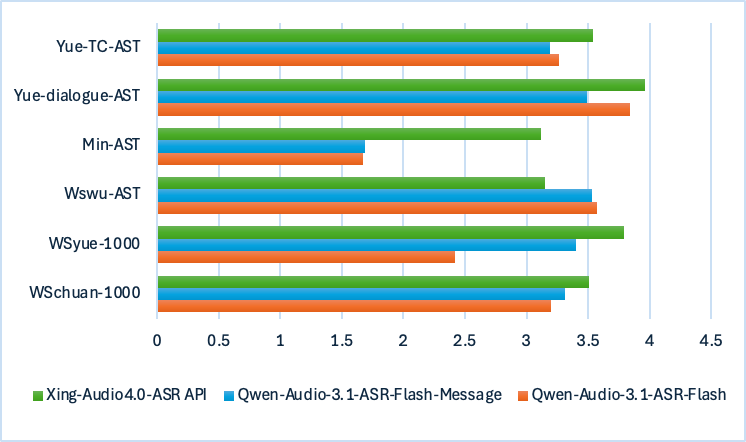} 
        \vspace{-1em}
	\caption{Dialect translation quality measured by Deepseek score. ($\uparrow$)}
	\label{fig:5}
\end{figure}

\begin{figure}[!htbp]
	\centering
	\includegraphics[width=1\linewidth]{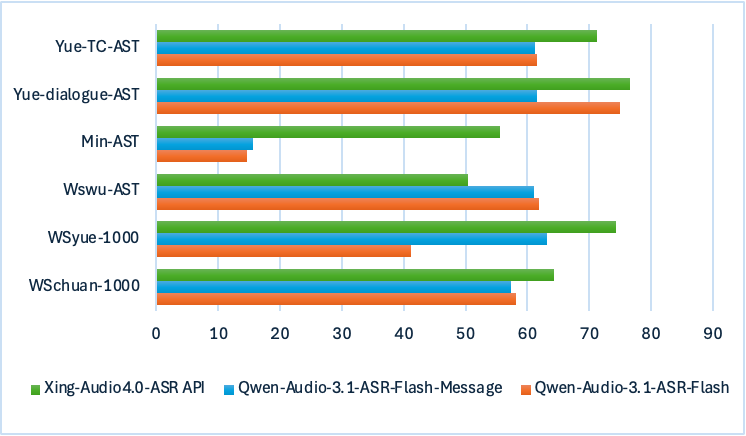} 
        \vspace{-1em}
	\caption{Dialect translation quality measured by Qwen3.8 consistency scoring. ($\uparrow$)}
	\label{fig:6}
\end{figure}

\begin{figure}[!htbp]
	\centering
	\includegraphics[width=1\linewidth]{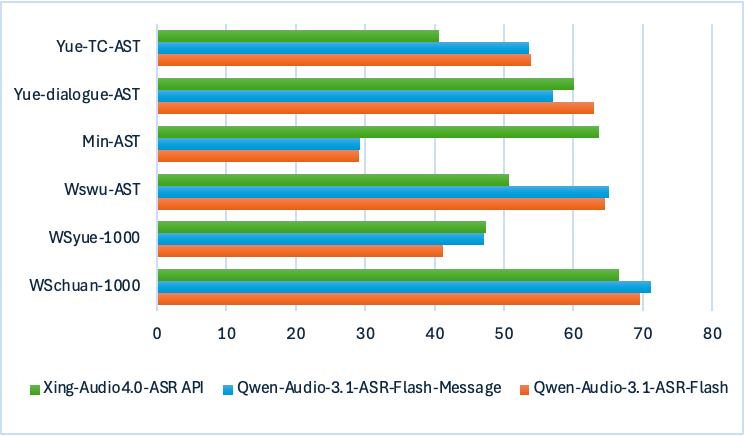} 
        \vspace{-1em}
	\caption{Dialect translation quality measured by BLEU. ($\uparrow$)}
	\label{fig:7}
\end{figure}

As shown in Figures~\ref{fig:5}--\ref{fig:7}, Xing-Audio4.0-ASR API achieves overall performance on public dialectal speech translation test sets that is slightly better than or broadly comparable to that of the other three third-party APIs, particularly for Cantonese and Sichuanese. On the internal test sets covering Minnan and Cantonese, Xing-Audio4.0-ASR API demonstrates a more pronounced performance advantage.

\subsubsection{Smart Text Summarization}

Smart text summarization is a key capability for achieving GSR Level~3: Semantic Reformulation. Unlike traditional ASR, which focuses primarily on verbatim transcription, semantic reformulation requires the model to comprehend the underlying meaning of spoken input and restructure colloquial, incomplete, or redundant expressions into fluent, standardized, and readable text while preserving the original semantics. This capability is particularly valuable in meeting transcription, telephone interactions, and voice input scenarios, where output readability and standardization are critical.

In this evaluation, we use the \texttt{Test\_Meeting} test set~\cite{zhang2022wenetspeech} to assess models' ability to generate smoothed and refined transcriptions. Following an LLM-as-a-Judge protocol (scored on a 0--5 scale), we evaluate model outputs across three dimensions matching our benchmark metrics: semantic faithfulness (\textbf{Fidelity}), linguistic \textbf{Fluency}, and overall \textbf{Readability}, along with their \textbf{Average} score. Detailed evaluation criteria and judging prompts are provided in the released evaluation scripts.

\begin{table}[htbp]
\centering
\small
\caption{LLM-as-a-Judge evaluation scores on smart text summarization (0--5, $\uparrow$).}
\label{tab:smart_llm_scores}
\begin{tabular}{lcccc}
\toprule
Model & Fidelity & Fluency & Readability & Average \\
\midrule
Qwen-Audio-3.1-ASR-Flash           & 4.72 & 4.29 & 4.17 & 4.39 \\
Qwen-Audio-3.1-ASR-Flash-Msg       & \textbf{4.82} & 4.39 & 4.33 & 4.51 \\
Doubao Audio Recognition 2.0       & 4.63 & 4.44 & 4.26 & 4.44 \\
Xing-Audio4.0-ASR API (smart=0)    & 4.71 & 4.28 & 4.16 & 4.38 \\
Xing-Audio4.0-ASR API (smart=1)    & 4.71 & 4.89 & 4.65 & 4.75 \\
Xing-Audio4.0-ASR API (smart=2)    & 4.70 & \textbf{4.97} & \textbf{4.69} & \textbf{4.79} \\
\bottomrule
\end{tabular}
\end{table}

As summarized in Table~\ref{tab:smart_llm_scores}, competing APIs exhibit distinct trade-offs across Fidelity, Fluency, and Readability. Overall, Xing-Audio4.0-ASR API demonstrates strong competitiveness, achieving clear advantages in Fluency, Readability, and Average score once text refinement is enabled, while remaining highly competitive on Fidelity.

Recognizing that different downstream applications impose varying requirements on text refinement, Xing-Audio4.0-ASR API provides three configurable refinement levels:
\textbf{Smart Level~0 (\texttt{smart=0}, No Refinement)} disables semantic refinement and only optimizes punctuation and inverse text normalization (ITN) in raw ASR outputs;
\textbf{Smart Level~1 (\texttt{smart=1}, Light Refinement)} performs lightweight smoothing by removing filler words and verbal disfluencies while correcting potential ASR errors; and
\textbf{Smart Level~2 (\texttt{smart=2}, Advanced Refinement)} conducts deeper structural reorganization---removing fillers and disfluencies, improving formatting, and refining sentence structure---while preserving critical logical relationships such as negation.

The evaluation results in Table~\ref{tab:smart_llm_scores} further confirm that increasing the refinement level substantially improves Fluency (from 4.28 to 4.97) and Readability (from 4.16 to 4.69), while Fidelity remains nearly unchanged (4.71 to 4.70) with only a negligible 0.01 trade-off. This highlights Xing-Audio4.0-ASR API's ability to produce polished, highly readable text without compromising semantic preservation.

\subsubsection{Contextual Awareness and Utilization}
Another enhanced capability of the Xing-Audio4.0-ASR API is context awareness and utilization. To evaluate this capability, we combine overall recognition metrics with named entity-related metrics to analyze the impact of contextual information on recognition performance. Specifically, we select the publicly available ContextASR benchmark and the GSR-PACE test set introduced in the GSREval benchmark. The detailed results are presented below.
\begin{table}[htbp]
\centering
\caption{WER (\%) on ContextASR with Different Context Strategies}
\label{tab:6}
\setlength{\tabcolsep}{1pt}
\small
\begin{tabular}{lccc ccc ccc}
\toprule
& \multicolumn{3}{c}{No Context}
& \multicolumn{3}{c}{Coarse Context}
& \multicolumn{3}{c}{Fine Context} \\
\cmidrule(lr){2-4} \cmidrule(lr){5-7} \cmidrule(lr){8-10}
Model & WER & NE-WER & NE-FNR
      & WER & NE-WER & NE-FNR
      & WER & NE-WER & NE-FNR \\
\midrule
Qwen-Audio-3.1-Flash
& \textbf{1.29} & \textbf{9.43} & \textbf{9.78} & \textbf{1.28} & \textbf{9.44} & \textbf{9.76} & 1.29 & 9.45 & 9.84 \\

Qwen-Audio-3.1-Flash-Msg
& 3.01 & 10.55 & 10.75 & 2.98 & 10.60 & 10.61 & 2.89 & 10.46 & 10.66 \\

Doubao-Audio-2.0
& 2.37 & 11.31 & 14.87 & 2.38 & 11.28 & 14.82 & 2.37 & 11.29 & 14.85 \\

Hy-ASR-3.0-Preview
& 1.35 & 9.77 & 11.17 & 1.36 & 9.77 & 11.18 & \textbf{1.25} & \textbf{7.04} & \textbf{4.26} \\

Xing-Audio4.0-ASR
& 3.71 & 23.60 & 43.88 & 3.64 & 23.01 & 42.61 & 2.32 & 10.32 & 12.84 \\
\bottomrule
\end{tabular}
\end{table}

\begin{table}[htbp]
\centering
\caption{WER (\%) on GSR-PACE with Different Context Strategies}
\label{tab:7}
\setlength{\tabcolsep}{5pt}
\begin{tabular}{lccccc}
\toprule
Model & No Context & Long Ctx. & Hotwords & Dialogue & Domain \\
\midrule
Qwen-Audio-3.1-Flash      & 5.93 & 5.98 & 4.52 & 5.72 & 6.00 \\
Qwen-Audio-3.1-Flash-Msg  & 5.94 & 5.93 & 5.86 & 5.84 & 6.03 \\
Doubao-Audio-2.0          & 9.17 & 6.82 & 7.50 & 7.11 & 8.84 \\
Hy-ASR-3.0-Preview        & \textbf{5.57} & \textbf{5.51} & 5.05 & 5.56 & \textbf{5.57} \\
Xing-Audio4.0-ASR API     & 6.99 & 4.92 & \textbf{3.06} & \textbf{4.14} & 6.70 \\
\bottomrule
\end{tabular}
\end{table}

As shown in the Table~\ref{tab:6} and Table~\ref{tab:7}, Xing-Audio4.0-ASR API achieves overall performance on public context-aware test sets that is broadly comparable to other third-party APIs. The results also demonstrate that incorporating coarse-grained and fine-grained contextual information significantly improves both WER and NE-WER. On our internal test sets, Xing-Audio4.0-ASR API shows a more pronounced advantage when contextual information and hotwords are provided. The evaluation scripts and API usage instructions will also be released as part of this open-source initiative.

Beyond these capabilities, we have observed growing interest in speaker diarization and dialogue state detection. These capabilities are also closely aligned with the aforementioned Level 4: Speech-Grounded Structuring, which focuses on structured processing based on speech input. Accordingly, the Xing-Audio4.0-ASR API also supports speaker diarization and dialogue state detection.

\subsubsection{Speaker diarization}
Speaker diarization is an essential capability for meeting and telephone applications. In this evaluation, we select several publicly available Chinese meeting diarization datasets, including AISHELL-4, AliMeeting, and RAMC. We adopt Diarization Error Rate (DER) and Time-constrained Permutation Word Error Rate (tcpWER) as evaluation metrics. DER measures speaker diarization errors, while tcpWER jointly accounts for speaker attribution errors and speech recognition errors, providing a more comprehensive assessment of speaker-aware transcription performance.
In addition, we evaluate the models on two internal test sets collected from real-world telephone scenarios. Both test sets contain telephone-channel recordings with challenging acoustic conditions, including background noise, diverse accents, and other real-world interference factors.
All evaluation scripts will be released as part of this project to facilitate the reproducibility of the reported results and support future research.

\begin{table}[htbp]
\centering
\caption{tcpWER and DER Results on AISHELL-4, AliMeeting, and RAMC ($\downarrow$)}
\label{tab:aishell4_alimeeting_ramc}
\small
\setlength{\tabcolsep}{6pt}
\begin{tabular}{lcc cc cc}
\toprule
& \multicolumn{2}{c}{AISHELL-4}
& \multicolumn{2}{c}{AliMeeting}
& \multicolumn{2}{c}{RAMC} \\
\cmidrule(lr){2-3} \cmidrule(lr){4-5} \cmidrule(lr){6-7}
Model & tcpWER & DER & tcpWER & DER & tcpWER & DER \\
\midrule
MAI-2-Transcribe
& 38.71 & 19.64 & 29.28 & 19.35 & 15.81 & 7.29 \\
ElevenLabs-Scribe-v2
& 35.25 & 18.40 & 34.94 & 22.49 & 19.50 & 8.91 \\
Doubao-Audio-2.0
& 26.85 & 13.36 & 31.03 & 21.90 & 29.98 & 17.75 \\
Qwen-Audio-3.1-Flash-Filetrans
& 20.09 & 11.56 & 33.08 & 20.28 & 19.27 & 9.00 \\
MOSS-Transcribe-Diarize-Pro
& 18.30 & 6.57 & \textbf{15.49} & 5.68 & \underline{21.24} & \underline{17.48} \\
VibeVoice-ASR-7B
& 23.87 & 12.90 & 37.60 & 27.50 & 18.50 & 13.29 \\
Xing-Audio4.0-ASR
& \textbf{15.01} & \textbf{4.61}
& 15.89 & \textbf{5.56}
& \textbf{15.49} & \textbf{5.90} \\
\bottomrule
\end{tabular}
\end{table}

\begin{table}[htbp]
\centering
\caption{DER(\%) Results of Telephone Channel Datasets ($\downarrow$)}
\label{tab:callhome_hunan_sichuan}
\begin{tabular}{lccc}
\toprule
Model & Callhome & Hunan test & Sichuan test \\
\midrule
MAI-2-Transcribe                & 18.46 & 17.55 & 8.98  \\
ElevenLabs-Scribe-v2             & \underline{33.14} & 20.90 & 12.72 \\
Doubao-Audio-2.0              & 55.86 & 31.26 & 22.47 \\
Qwen-Audio-3.1-Flash-Filetrans    & 25.86 & 22.80 & 13.27 \\
MOSS-Transcribe-Diarize-Pro     & \underline{18.12} & \underline{17.73} & \underline{19.61} \\
VibeVoice-ASR-7B                & 18.99 & 25.15 & 16.41 \\
Xing-Audio4.0-ASR API           & \textbf{14.67} & \textbf{15.22} & \textbf{8.33}  \\
\bottomrule
\end{tabular}
\end{table}

As shown in the Table~\ref{tab:aishell4_alimeeting_ramc} and Table~\ref{tab:callhome_hunan_sichuan}, Xing-Audio4.0-ASR API demonstrates an overall advantage in Diarization Error Rate (DER) compared with other third-party APIs across the speaker diarization test sets. This advantage is particularly evident on the AliMeeting dataset, which contains a relatively high proportion of overlapping speech.
Furthermore, comparisons between the meeting datasets and telephone-channel test sets show that Xing-Audio4.0-ASR API achieves a notable performance advantage in telephone-channel scenarios, demonstrating its robustness under challenging acoustic conditions.

It is worth noting that the underlined results indicate cases where the corresponding APIs failed to return outputs due to their built-in safety control mechanisms. In these cases, we calculate the evaluation metrics using only the utterances for which valid outputs were successfully returned.

\subsubsection{Turn State Detection}
Turn-taking is one of the most fundamental interaction mechanisms in natural human conversation. During a conversation, listeners continuously integrate acoustic cues, such as speech prosody and utterance-final intonation, with semantic information to predict whether the current speaker is about to finish speaking, even before the speaker has fully completed their utterance. This enables listeners to take the floor or provide feedback at appropriate moments, making turn-taking capability essential for fluent and natural conversational interactions.

Xing-Audio4.0-ASR API incorporates \textbf{Turn}, an efficient turn-taking state prediction module driven by streaming acoustic representations and streaming ASR transcripts, trained with a transcript-completion strategy. Specifically, during training, the tail of the transcript is randomly masked and the model is required to reconstruct the missing ending prior to predicting the turn state. This cuts off the shortcut of relying solely on full-text semantics and compels the LLM to attend to tail-end prosodic cues encoded by the audio encoder---fundamentally mitigating the text-shortcut problem in acoustic--semantic turn-taking prediction. As a result, when acoustic cues indicate end-of-turn despite delayed or truncated ASR transcripts, Turn can recover missing tail characters and output \texttt{<complete>}; conversely, when acoustic cues signal continuation despite seemingly complete transcripts, it integrates acoustic evidence to output \texttt{<incomplete>}. Moreover, when acoustic and textual cues conflict, the intermediate task of tail-word prediction acts as an implicit calibration mechanism, substantially improving the robustness of turn-taking prediction in streaming scenarios.

For public evaluation, we select the EasyTurn-ZH and EasyTurn-EN test sets and align the model outputs with the corresponding turn-state annotations. The dataset labels and evaluation protocols for both test sets will also be released as part of this project to facilitate reproducibility and further research.

\begin{table}[htbp]
\centering
\caption{Turn Detection Accuracy (ACC, \%, $\uparrow$)}
\label{tab:turn-acc}
\small
\setlength{\tabcolsep}{6pt}
\begin{tabular}{lccc}
\toprule
Model & Media & Cantonese & Shanghainese \\
\midrule
EasyTurn                  & 81.34 & --    & --    \\
X2-Turn~\cite{fu2026x2}                   & 67.18 & 36.81 & 15.75 \\
Qwen-Audio-3.1-Realtime   & 92.35 & 78.55 & 81.10 \\
Step-Audio-3-Realtime    & 84.33 & 62.99 & 76.38 \\
Xing-Audio4.0-ASR         & \textbf{98.92} & \textbf{81.08} & \textbf{83.86} \\
\bottomrule
\end{tabular}
\end{table}

\begin{table}[htbp]
\centering
\caption{Fine-grained Turn Detection Accuracy (ACC, \%, $\uparrow$)}
\label{tab:easyturn-fine}
\small
\setlength{\tabcolsep}{3pt}
\begin{tabular}{lcccccc}
\toprule
& \multicolumn{4}{c}{EasyTurn-ZH} & \multicolumn{2}{c}{EasyTurn-EN} \\
\cmidrule(lr){2-5} \cmidrule(lr){6-7}
Model & Complete & Incomplete & Backchannel & Interrupt & Complete & Incomplete \\
\midrule
EasyTurn
& 96.33 & 97.67 & 91.00 & 98.00 & 77.67 & 88.96 \\

SoulX-Duplug~\cite{yan2026soulx}
& 89.33 & 79.33 & -- & -- & 92.10 & 84.60 \\

X2-Turn
& 91.00 & 93.00 & \textbf{96.00} & -- & 89.62 & \textbf{90.64} \\

Qwen-Audio-3.1-Realtime
& 94.67 & 90.67 & 80.00 & 97.00 & 94.03 & 82.61 \\

Step-Audio-3-Realtime
& 88.33 & 86.33 & 44.00 & 80.00 & 94.03 & 82.61 \\

Xing-Audio4.0-ASR
& \textbf{97.67} & \textbf{94.33} & 89.00 & \textbf{98.00} & \textbf{97.48} & 72.57 \\
\bottomrule
\end{tabular}
\end{table}

As shown in the Table~\ref{tab:turn-acc} and Table~\ref{tab:easyturn-fine}, the turn state detection capability of Xing-Audio4.0-ASR achieves performance broadly comparable to that of existing real-time APIs in the industry. In particular, Xing-Audio4.0-ASR API demonstrates a notable advantage in dialectal speech endpoint detection scenarios.

\section{Conclusion}
In this technical report, we presente \textbf{Xing-Audio4.0-ASR}, a unified speech foundation model built upon the \textbf{Generative Speech Recognition (GSR)} paradigm and its four-level progressive capability hierarchy: \textit{Verbatim Transcription}, \textit{Normalized Reformulation}, \textit{Semantic Reformulation}, and \textit{Speech-Grounded Structuring}. Moving beyond conventional word-for-word transcription, Xing-Audio4.0-ASR integrates a speech encoder, a lightweight Mixture-of-Experts (MoE) adapter, a CTC auxiliary branch, and a pretrained LLM to unify multilingual and multi-dialectal recognition, semantic refinement, contextual adaptation, and structured speech understanding within a single framework.

To support both high output quality and practical deployment efficiency, we established a coordinated training and inference framework. On the training side, our three-stage pipeline, combining \textbf{ReCoT} self-distillation for cross-modal alignment (Stage~1), structured data curation for Semantic Reformulation (Stage~2), and reinforcement learning with \textbf{Reverse Hard-Case Mining} and a \textbf{Four-Dimensional Verifiable Reward} (Stage~3), effectively balances acoustic faithfulness, instruction adherence, and contextual hotword precision. On the inference side, the proposed \textbf{Domino} draft model for speculative decoding decouples causal modeling from parallel block drafting and employs a low-rank logit-space correction head to enhance temporal dependencies among draft tokens, delivering decoding speedups of $3.67\times$--$7.98\times$ without compromising recognition accuracy.

Furthermore, building upon the \textbf{GSREval enchmark} alongside public benchmarks and internal telecommunications corpora, we conducted comprehensive evaluations across general and telephone-channel ASR, multi-dialect ASR, dialectal speech translation, smart text summarization, contextual utilization, speaker diarization, and turn state detection. Experimental results demonstrate that Xing-Audio4.0-ASR achieves competitive or state-of-the-art performance against leading industry APIs, with particularly pronounced advantages in narrowband telephone channels, multi-dialectal robustness, and real-world conversational structuring. We will release the evaluation scripts and protocols for Xing-Audio4.0-ASR to promote transparency and reproducibility in the community.

\section{Contributions and Acknowledgments}
All authors of Xing-Audio4.0-ASR are listed in alphabetical order by first name.

Authors: Bing Ma, Boqing Liu, Changhao Shan, Chao Wang, Guangmin Xia, Hang Lv, Hongjie Chen, Hui Zhang, Jian Kang, Jie Li, Jing Zhou, Kelan Kuang, Mengjie Du, Miao Liu, Pengyu Xu, Qihan Hu, Qing Wang, Wenxin Duo, Xuechao Zhu, Yan Yang, Yanbing Yang, Yi Liu, Yiming Zhou, Yongxiang Li, Yu Chen, Zhongjiang He

\bibliographystyle{IEEEtran}
\bibliography{ref}




\end{document}